\documentclass[letterpaper, 10 pt, conference]{ieeeconf}  

\IEEEoverridecommandlockouts                              
\usepackage[utf8]{inputenc}
\usepackage[T1]{fontenc}
\usepackage{xcolor}
\usepackage{graphicx}
\usepackage{tcolorbox}
\usepackage{booktabs}
\usepackage{tabto}
\usepackage{listings}

\definecolor{mycolor}{RGB}{0,0,0}

\title{\LARGE \bf
Information-Extraction Enhanced Retrieval-Augmented Generation \\ for Input-Query Determination of Surgical Risk Calculation Tools
}

\author{Bo Yang$^{1}$, Konosuke Temmei$^{1}$, Shinji Takamune$^{3}$, Rui Sugeta$^{3}$, Miho Hashimoto$^{3}$, \\
Akinori Kuriyama$^{3}$, Kengou Higashi$^{3}$, Toshiharu Sassa$^{3}$, Hideyuki Tanaka$^{3}$, Sumihiro Shirai$^{3}$, \\
Hidehisa Soejima$^{3}$, Koichi Nakao$^{3}$, Shuhei Noyori$^{1}$, Junko Watanabe$^{1}$, \\
Mieko Shimizu$^{1}$, Keiichirou Okamoto$^{2}$, Masahiro Kubo$^{1}$
\thanks{$^{1}$NEC Corporation, Tokyo, 108-8001 Japan
        {\tt\small bo-yang@nec.com}}%
\thanks{$^{2}$NEC Solution Innovators, Ltd., Fukuoka city, Fukuoka, 810-0001 Japan
        {\tt\small }}%
\thanks{$^{3}$Saiseikai Kumamoto Hospital, Kumamoto city, Kumamoto, 861-4193 Japan
        {\tt\small }}%
\thanks{\hspace*{-\parindent}\rule{0.4\columnwidth}{0.4pt}\newline
        \hspace*{\parindent}\textcopyright~2026 IEEE.  Personal use of this material is permitted.
        Permission from IEEE must be obtained for all other uses, in any current or future media,
        including reprinting/republishing this material for advertising or promotional purposes,
        creating new collective works, for resale or redistribution to servers or lists,
        or reuse of any copyrighted component of this work in other works.}%
}

\begin{document}

\maketitle
\thispagestyle{plain}
\pagestyle{plain}

\begin{abstract}
It is inefficient and expensive to have clinicians manually pull information from electronic medical records (EMRs) and decide the inputs for systems like surgical risk calculators, such as extracting relevant information from multiple EMR notes for deciding whether to input "yes" or "no" for "hypertension history" or "smoking history". 
Recent advances in large language models (LLMs) enable context-aware extraction of relevant information from EMRs, but performance is suboptimal without task-specific fine-tuning.
We propose a novel pipeline with retrieval-augmented generation (RAG) enhanced by related information extracted on the basis of named entity recognition (NER) and LLMs, for determining the input queries of surgical risk calculators automatically.
The proposed methodology consists of two stages with a simple idea: the first stage identifies the scope of relevant information from a certain text, while the second stage makes decisions based on the information extracted in the first stage.
Using anonymized real-world hospital data, we demonstrated the effectiveness of an information-extraction-based RAG approach that identifies input values by retrieving similar information together with examples of input values achieved precision, recall, and f1-score of 0.8258, 0.8356, and 0.8073, respectively, outperforming the best baseline that uses LLMs directly, which achieved 0.6404, 0.7009, and 0.6067.
\end{abstract}

\begin{figure*}[thpb]
  \centering
  \includegraphics[scale=0.27]{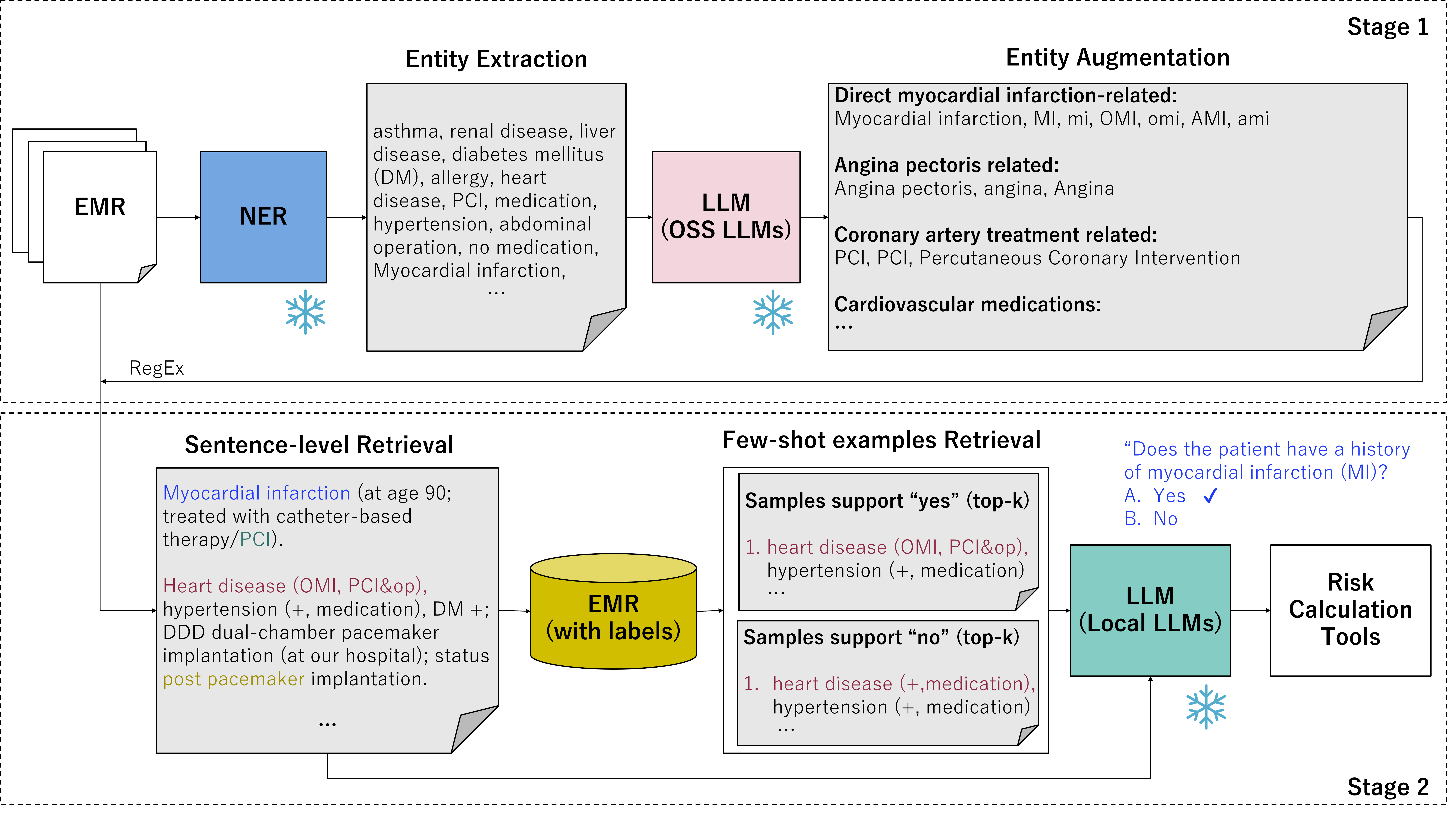}
  \caption{\textbf{Overview of the proposed two-stage pipeline, illustrated with the query “Does the patient have a history of myocardial infarction (MI)?”} Stage 1: An NER model extracts entities from EMR notes, which an LLM consolidates into a keyword list. Stage 2: Sentences matching these keywords are used to retrieve similar, labeled examples from pre-annotated EMR notes, and the LLM generates the final answer to the query using a few-shot method.}
  \label{figurelabel}
\end{figure*}

\section{INTRODUCTION}

Determining input values for risk calculation tools—such as surgical or health risk calculators—requires clinicians to manually review relevant patient information in the electronic medical records (EMRs) or electronic health records (EHRs), a time-consuming process that increases their workload.
Hence, an effective and robust AI system is strongly demanded that can streamline documentation, reduce clinician burden, and enable consistent staging.
Recent progress in deep learning-based generative AI, has enabled input queries for risk calculators to be automatically determined by analyzing corresponding data from EHRs or EHRs \cite{c1}\cite{c2}. 
Although information-extraction technologies—such as named entity recognition (NER), relation extraction (RE), and event extraction (EE)—offer effective means of converting unstructured plain text into structured knowledge, it remains challenging to accurately determine the input queries required for downstream applications, including surgical and health risk calculators \cite{c3}.

Traditional approaches for extracting clinical information are predominantly rule-based or dictionary-based, performing reasonably across many tasks \cite{c4}.
Nevertheless, hand-crafted rules often struggle to accommodate the broad variability inherent in clinical language.
As machine learning has rapidly advanced, bidirectional long short-term memory (Bi-LSTM) networks have emerged as an effective approach for NER to identify medical entities in unstructured text, owing to their ability to capture both local and long-range contextual relationships \cite{c5}.
Bidirectional Encoder Representations from Transformers (BERT) \cite{c6} and robustly optimized BERT approach (RoBERTa) \cite{c7} are pretrained language models widely used for extracting information; trained on large-scale corpora, they yield semantically rich contextual embeddings that benefit not only NER but also RE and EE tasks.
Recently, large language models (LLMs) trained on massive unlabeled corpora have demonstrated impressive capabilities on tasks such as information extraction, summarization, and dialogue generation, often requiring little or no task-specific annotation \cite{c8}. 
Despite these advances, for downstream training for specific domain adaptation, state-of-the-art methods still depend on substantial, carefully annotated datasets, which are costly and labor-intensive to create.

To address these challenges, Jimenez et al. proposed PANDORA to retrieve relevant information and constructed a knowledge base to support the implementation of clinical risk scores \cite{c9}.
However, directly applying zero-shot, non-fine-tuned LLMs for information extraction has been shown to under perform BERT-based models on complex and challenging information-extraction tasks \cite{c10}.
Lopez et al. proposed clinical entity augmented retrieval (CLEAR), which uses regular expressions (RegEx) to retrieve note chunks containing clinical named entities without additional training \cite{c11}.
The retrieved note chunks are then used to support retrieval-augmented generation (RAG) \cite{c12} for downstream queries.
However, this approach relies on an ontology such as unified medical language system (UMLS) \cite{c13}, and the retrieved note chunks still contain substantial noise, which degrades performance on downstream tasks.

In this study, we propose a two-stage pipeline for automatically determining input queries for surgical risk calculators. 
In the first stage, we combine NER with LLMs for extracting relevant information at the sentence level: a NER model pre-trained on Japanese medical corpora extracts medical entities from EMR notes, and an LLM then organizes them by classifying entities into categories (e.g., symptoms, diseases), augmenting them with synonymous or closely related terms, and removing duplicates.
Subsequently, all augmented entities are consolidated into a keyword list, which is then used to identify sentences relevant to these entities.
In the second stage, we treat the extracted relevant sentences as queries to retrieve similar example sentences from a labeled corpus and use their pre-annotated labels as answers to the surgical risk calculator’s input queries. 
We also adopt a RAG approach, prompting an LLM with both the retrieved labeled examples and noisy sentences to generate the final input query for the surgical risk calculator.
The proposed pipeline outperformed baselines that directly apply an LLM without fine-tuning for both extracting information and determining input-query. 
These findings highlight the potential of the proposed pipeline to not only address the challenges of automating inputs for surgical risk calculators but also set a new standard for similar query-determination tasks by extracting structured information from unstructured text.


\section{PROPOSED METHOD}

Overview of the proposed two-stage pipeline is illustrated in \textbf{Fig. 1.} with the query “Does the patient have a history of myocardial infarction (MI)?” 

\subsection{Stage 1: Combining NER and LLMs for information extraction}
We apply a NER model pretrained on Japanese clinical text to extract medical entities (e.g., symptoms, diagnoses, diseases, medications) from EMR notes \cite{c14}.
As a baseline, we consider the CLEAR pipeline, which performs LLM-based zero-shot NER, and the performances of these approaches are compared in our experiments.
Because NER is run line by line on EMR notes, the extracted entities often appear as duplicates, and many are unrelated to the target phenotype, MI.

Unlike CLEAR, which leverages the UMLS ontology to filter relevant entities, we use open-source LLMs (e.g., Claude Sonnet-4 \cite{c15}) to organize the extracted entities into semantically coherent categories—directly MI-related, angina pectoris–related, cardiovascular medications, and so forth—guided by the prompt shown in \textbf{Fig. 2.}
We attempted two- and three-prompt strategies to achieve our objectives, but found that zero-shot chain-of-thought (CoT) prompting alone performed sufficiently well, categorizing entities, augmenting the entity set, and consolidating duplicates.
All augmented entities are consolidated into a keyword list, which is then used to identify myocardial-infarction–related sentences in EMR notes through regular-expression (RegEx) matching.

\begin{figure}[thpb]
  \centering
    \begin{tcolorbox}[width=0.48\textwidth, title=User Prompt (medical entities argumentation), fontupper=\small]
    A comma-separated list comprising short phrases and keywords is provided below.

    \vspace{1\baselineskip}
    First, carefully review this list and \textbf{extract information that is informative for assessing the possibility of a prior history of myocardial infarction} (MI).
    
    \vspace{1\baselineskip}
    Subsequently, with reference to the extracted items, \textbf{judiciously augment the list with entries pertaining to heart disease, including diagnoses, symptoms, medications, and treatments.}

    \vspace{1\baselineskip}
    Finally, for all keywords, append and enumerate any synonyms and abbreviations, distinguishing uppercase and lowercase forms, and \textbf{present the consolidated list}.

    \vspace{1\baselineskip}
    \textcolor{red}{\{entities obtained by NER\}}
    \end{tcolorbox}
  \caption{\textbf{User Prompt for medical entities argumentation.} This prompt leverages chain-of-thought (CoT) reasoning to categorize entities, augment the entity set, and de-duplicate entity mentions.}
  \label{figurelabel-1}
\end{figure}

\subsection{Stage 2: Information extraction enhanced RAG}

\begin{figure}[thpb]
  \centering
    \begin{tcolorbox}[width=0.48\textwidth, title=User Prompt (answer generation for input query), fontupper=\small]
    \textbf{Medical Record:} \\
    \textcolor{red}{\{sentences retrieved from Stage 1\}}
    
    \vspace{1\baselineskip}
    \textbf{Keywords related to "History of Myocardial Infarction":} \\
    \textcolor{red}{\{keywords obtained from Stage 1\}}
    
    \vspace{1\baselineskip}
    \textbf{Decision criteria for the Risk Calculator item "History of Myocardial Infarction":} \\
    1. If the medical record contains any of the above keywords related to a history of myocardial infarction and it allows definitive confirmation that the patient suffered a prior myocardial infarction, classify as "Yes". \\
    2. If the medical record contains none of the above keywords, classify as "No". \\
    3. Even if generic terms such as "heart disease" appear, if a prior myocardial infarction cannot be definitively established, classify as "No". \\
    4. If expressions such as "suspected myocardial infarction" are present, because a prior myocardial infarction cannot be confirmed, classify as "No".

    \vspace{1\baselineskip}
    \textbf{Examples of Determining Input Variables from Electronic Medical Record (EMR) Information:} \\
    \textcolor{red}{\{similar samples (with labels as the answer) retrieved from the pre-annotated EMR notes\}}

    \vspace{1\baselineskip}
    \textbf{For the input value of the Risk Calculator item "History of Myocardial Infarction", choose only one of the following options:}
    
    A. Yes \\
    B. No 
    \end{tcolorbox}
  \caption{\textbf{User Prompt for input query answer generation.} Three factors needed to be put into the prompt: sentences retrieved from Stage 1, keywords obtained from Stage 1, and similar samples (with labels as the answer) retrieved from the pre-annotated EMR notes.}
  \label{figurelabel-2}
\end{figure}

Unlike PANDORA, which feeds entire EMR notes to a LLM, and CLEAR, which supplies entity-augmented retrieved note chunks, our approach restricts the context to the sentences in single lines retrieved via entity matching in Stage 1 to minimize noise when determining the required input variables.
We cast the extraction of inputs needed by risk calculators as a question-answering (Q\&A) task and prompt local LLMs specifically fine-tuned for Japanese (e.g., Llama-3.3 Swallow-8B \cite{c16}, Llama-3.3 Swallow-70B \cite{c17}) as well as models with strong Japanese capabilities (e.g., Qwen-32B \cite{c18}).
In our experiments, providing only the selected sentences and prompting the LLM to output an answer (e.g., “yes” or “no”) to a predefined question such as “Does the patient have a history of myocardial infarction (MI)?” often outperformed using entire EMR notes as input.
Nevertheless, certain items in the risk calculators remain challenging, likely because the models lack task-specific knowledge in a zero-shot setting, even when elaborately handcrafted decision criteria are provided in the user prompt as shown in \textbf{Fig. 3}. 

To mitigate these failure modes without incurring the cost of fine-tuning, we adopt few-shot prompting.
Accordingly, we annotate a small subset of real-world EMR records at the sentence level with labels indicating whether each sentence answers the input query.
We then perform RAG with semantic search to retrieve similar exemplars from the annotated EMR corpus, conditioning on the sentences selected in Stage 1 as shown in \textbf{Fig. 3}.
Inspired by Ext2Gen \cite{c19}, we include both sentences labeled “yes” and “no” in the exemplars.
Although doing this introduces controlled noise, this mixture improves robustness and reduces overfitting in generation.

Within the system prompt, we specify a structured output schema and a templated scaffold that constrains the model’s responses to two fields ("Judgment" and "Reason"), as shown in \textbf{Fig. 4}. 
"Judgment" denotes the final answer to the input query, whereas "Reason" articulates the supporting rationale, thereby enhancing transparency and somewhat mitigating the black-box opacity of LLMs.

\begin{figure}[thpb]
  \centering
    \begin{tcolorbox}[width=0.48\textwidth, title=System Prompt (answer generation for input query), fontupper=\small]
    As a knowledgeable physician, please determine the input value of the Risk Calculator item on the basis of the medical record and decision criteria provided. Please return a JSON object with the keys "Judgment" and "Reason" containing the classification and the rationale.
    
    \vspace{1\baselineskip}
    \textbf{Response Template:} \\
    \{\\
    \hspace*{1em}"Judgment": "answer to the input query", \\
    \hspace*{1em}"Reason": "rationale for choosing the answer" \\
    \}

    \end{tcolorbox}
  \caption{\textbf{System Prompt for input query answer generation.} The prompt explicitly specifies a JSON-formatted output consisting of two fields: "Judgment" and "Reason", which denote "answer to the input query" and "rationale for choosing the answer", respectively. }
  \label{figurelabel-3}
\end{figure}


\section{EXPERIMENTS}

We conducted experiments for Stage 1 and Stage 2 separately.
We used the Japanese National Clinical Database (NCD) risk calculator (NCD risk calc.), which has performed effectively across multiple studies and, reliably estimates postoperative risks, including operative mortality, re-operation for bleeding, and stroke \cite{c20}\cite{c21}.
The primary objective was to validate a method for automatically determining input values for items in the NCD risk calc. from unstructured clinical narratives recorded in the EMR system.

We analyzed 1,202 initial outpatient visit records for patients who underwent surgical resection for malignant gastric tumors at Saiseikai Kumamoto Hospital between October 2011 and March 2024,
covering 16 items selected from around 50 NCD risk calc. items.
The data were annotated under the supervision of board certified surgeon in gastroenterology at the hospital.
Every line of the target EMR notes is prefixed with a line number, as illustrated in \textbf{Fig. 5}.
Each line is evaluated for information relevant to the NCD risk calc. item. 
When such information is present, we annotate the corresponding input value (e.g., “yes,” “no,” or the number of cigarettes) as the label and record the associated line number(s); when absent, the line number is recorded as “x.”, as illustrated in \textbf{TABLE I}.

\begin{figure}[htp]
  \centering
    \begin{tcolorbox}[width=0.48\textwidth, title=Annotation Sample, fontupper=\small]
    1. \textbf{Current Medical History} \\
    2. \textcolor{cyan}{Patient has been under regular medical care for \textbf{hypertension} at a local clinic.} \\
    3. During a routine health check, an irregularity in the gastric mucosa was detected. The patient was referred for further evaluation and treatment today. \\
    4. \textbf{Smoking History} \\
    5. \textcolor{violet}{\textbf{Smokes} (+) from 20 to 30 years old. \textbf{10 cigarette}  } \\
    6. Discussed the need for smoking cessation and weight loss (approximately -10 kg). \\
    7. \textbf{Past Medical History} \\
    8. \textcolor{orange}{\textbf{Hypertension (+, medication)}} \\
    9. Respiratory disease \\
    10. \textcolor{purple}{History of \textbf{PCI (percutaneous coronary intervention)}. Currently taking \textbf{aspirin}.} \\
    11. \textcolor{teal}{ASD (atrial septal defect) closure surgery}. \\
    12. \textcolor{blue}{heart disease (+, medication), allergy (-), asthma (-), liver disease (-)}  \\
    12. \textbf{Family History} \\
    13. Mother: Bladder cancer; Brother: Gastric cancer \\
    14. \textbf{Treatment History} \\
    15. ...
    
    \end{tcolorbox}
  \caption{\textbf{Annotation samples from EMR notes.} Each line in the annotation examples is prefixed with its line number. {\color{mycolor}We then use the Stage-1 keyword list to identify relevant sentences via RegEx matching on the keywords in each sentence, which are identified by the NER model.}}
  \label{figurelabel-4}
\end{figure}

\begin{table}[htp]
    \centering
    \caption{Annotation label samples} 

    \resizebox{0.41\textwidth}{!}{
    \begin{tabular}{c|c|c}
    \toprule
    \textbf{NCD item} & \textbf{label} & \textbf{line No.} \\ 
    \hline
    History of hypertension  &  yes   & 2, 8   \\
    History of smoking  &  yes  &  5   \\
    number of cigarettes smoked  &  10  &  5   \\
    History of PCI  &   yes  &  10 \\
    History of cardiac surgery  &  yes  & 11 \\
    history of myocardial infarction & no & 12 \\
    history of PAD-related surgery  & none & x \\
    
    \bottomrule
    \end{tabular}
    }
    \label{tab:1}
\end{table}

\subsection{Experiment settings for Stage 1}

As a baseline for information extraction, for each clinical note, we prompted an LLM to locate and return the exact EMR lines needed to determine the corresponding input value.
We designed item-specific prompts for each variable in the NCD risk calc., all instantiated from a shared template.
Although the EMR data were anonymized, we executed this method exclusively on locally hosted LLMs (Llama-3.1 Swallow-8B, Llama-3.3 Swallow-70B, and Qwen-32B) to further safeguard real-world hospital EMRs.
For our proposed pipeline combing NER with LLM, we used a medical NER model pretrained by NEC Biometric Research and employed the Claude Sonnet-4 model to perform entity augmentation.
To assess the utility of LLM-based augmentation, we also evaluated a NER-only baseline that relied solely on the raw NER outputs.

Because the NER model tended to over-generate low-frequency entities, we applied frequency filtering and retained only entities appearing more than twice; this empirically yielded the best performance for the NER-only variant.
To illustrate with a concrete example, low-frequency terms such as “coronary artery bypass grafting” and “pacemaker implantation” (occurring fewer than twice in the corpus) are typically discarded by an NER-only baseline, whereas they are retrained by our proposed method. 
Furthermore, our method expands coverage to clinically salient but sparsely observed entities that the NER-only baseline fails to learn; for example, it captures the association between the medication “rivaroxaban” and “myocardial infarction,” thereby extracting more accurate information.

\subsection{Experiment results for Stage 1}

\begin{table}[htp]
    \centering
    \caption{Experiment results of Stage 1: Baselines using LLMs} 

    \resizebox{0.47\textwidth}{!}{
    \begin{tabular}{cccc}
    \toprule
                            & \textbf{Precision}    & \textbf{Recall}   & \textbf{F1-score}     \\ \hline
    Llama-3.1 Swallow-8B    &  .7825               & .6441            & .6634                \\ 
    Llama-3.3 Swallow-70B   &  .7611               & .6647            & .6744                \\
    Qwen-32B                &  .7621               & .6629            & .6717                \\
    \bottomrule
    \end{tabular}
    }
    \label{tab:2-1}
\end{table}

\begin{table}[htp]
    \centering
    \caption{Experiment results of Stage 1: NER-only method and proposed methods using NER and LLM} 

    \resizebox{0.47\textwidth}{!}{
    \begin{tabular}{cccc}
    \toprule
                            & \textbf{Precision}            & \textbf{Recall}             & \textbf{F1-score}           \\ \hline
    NER-only                &  $.8638 \pm .025$             & $.8419 \pm .021$            & $.8417 \pm .019 $                 \\
    Proposed                &  $.9058 \pm .016$             & $.9278 \pm .017$            & $.9154 \pm .013 $                 \\
    \bottomrule
    \end{tabular}
    }
    \label{tab:2-2}
\end{table}

To evaluate each method, we compared the extracted information against the annotated labels and computed precision, recall, and f1-score for two classes—"NCD-item-relevant" and "NCD-item-irrelevant"—using a partial-match criterion at the row level. 
We performed 5-fold cross-validation to ensure a fair assessment and report the average across folds as the final result.
As shown in \textbf{TABLE II} and \textbf{TABLE III}, the proposed method substantially outperforms all baseline configurations using open-source LLMs.
Relative to the NER-only variant, it achieves the highest precision, recall, and f1-score.
These results demonstrate not only that the proposed method has superior information-extraction accuracy in Stage 1 but also that LLM-based entity augmentation materially improves performance.

\subsection{Experiment settings for Stage 2}

For a baseline method, we concatenate a single EMR note with the description of one NCD risk calc. item and prompt a LLM to infer the item’s input value.
For the proposed method, we prompt an LLM with the text span of the relevant EMR line extracted in Step 1 of our pipeline, a concise explanation of the target item, including salient keywords, and a small set of retrieved in-context examples. 
The model then outputs the item’s value.
As illustrated in \textbf{Fig. 1.}, the retrieval component selects top-6 in-context examples (for example, top-3 for "yes" and top-3 for "no") that support both possible answers to the query “Does the patient have a history of myocardial infarction (MI)?”.
For instance, “complete atrioventricular block” is associated with a “yes” label, whereas “complete atrioventricular block (-)” supports “no.” 
Because these strings are lexically similar and differ only by subtle polarity markers, they are difficult for an LLM to disambiguate in isolation. 
Providing representative few-shot examples in context helps the model attend to these cues and improves labeling accuracy.

As for ablation, to isolate the contribution of in-context examples, we include a zero-shot variant that omits the examples while keeping the other prompt components unchanged.
We evaluate the baseline, zero-shot, and few-shot variants across four locally hosted LLMs: Llama 3.1 Swallow-8B, Llama 3.3 Swallow-70B, and Qwen-32B.
We employ Qwen-Embedding-8B to compute sentence embeddings and perform semantic retrieval via cosine similarity \cite{c22}; the resulting annotation embeddings are stored in ChromaDB, which serves as the vector database \cite{c23}.

\subsection{Experiment results for Stage 2}

\begin{table}[htp]
    \centering
    \caption{Experiment Results of Stage 2} 

    \resizebox{0.47\textwidth}{!}{
    \begin{tabular}{cccc}
    \toprule
                                & \textbf{Precision}    & \textbf{Recall}   & \textbf{F1-score}     \\ \hline
    Baseline (Swallow-8B)       & .5491                & .6073            & .4678                \\ 
    Baseline (Swallow-70B)      & .5893                & .7156            & .5639                \\
    Baseline (Qwen-32B)         & .6404                & .7009            & .6067                \\
    \hline  
    zero-shot (Swallow-8B)      & .7348                & .7770            & .7267                \\
    zero-shot (Swallow-70B)     & .7923                & .8174            & .7759                \\
    zero-shot (Qwen-32B)        & .8133                & .8064            & .7854                \\
    \hline
    Proposed (Swallow-8B)       & .7964                & .7919            & .7681                \\
    Proposed (Swallow-70B)      & \textbf{.8258}       & \textbf{.8356}   & \textbf{.8073}       \\
    Proposed (Qwen-32B)         & .8255                & .8075            & .7945                \\
    \bottomrule
    \end{tabular}
    }
    \label{tab:3}
\end{table}

We evaluate LLM-inferred input values for NCD risk calc. items as a multiclass classification task, scoring exact matches against gold-standard annotations and reporting precision, recall, and f1-score.
Among the 16 items, 2 are binary, 11 are three-class, and 11 are four-class.
Numeric fields (e.g., years smoked, cigarettes per day) are assessed under a binary exact-match criterion (correct vs incorrect).
 {\color{mycolor}As shown in \textbf{TABLE IV}, the proposed method consistently and greatly outperforms the baseline across all open-source LLMs.}
Moreover, adding few-shot exemplars yields substantial additional gains over the zero-shot variant. 
These results indicate that our information extraction enhanced RAG pipeline improves input-value determination for surgical risk calculators, and that in-context examples provide complementary benefits beyond the zero-shot setting.


\section{DISCUSSION}

\subsection{Information extraction}

The Baseline method is effective at extracting similar or paraphrased expressions but unstable for extracting named entities, while NER-only method is strong at extracting named entities but poor at extracting similar expressions. 
In contrast, the proposed method executes entity augmentation on the basis of the entity extraction of NER and extracts higher-precision information.
On the basis of the extraction results for each NCD risk calc. item, from expressions in medical documents such as “smoking” and “hypertension,” the proposed method can directly determine whether information related to “smoking history” or “hypertension” is present or absent, resulting in extracting more accurate information.
Conversely, for descriptions related to “history of myocardial infarction” and “history of cardiac surgery”, the proposed method makes judgments using indirect expressions such as “coronary artery bypass grafting (CABG)” and “angina,” resulting in extracting less accurate information.
Employing LLMs for entity augmentation yields a richer set of entity mentions by enumerating semantically similar expressions and orthographic variants, including case-normalized forms, abbreviations, and spelled-out equivalents.

\subsection{Information extraction enhanced RAG}

In the input-value determination task, the proposed method outperforms the baselines in both zero-shot and few-shot settings, largely because Step 1 constrains the candidate information span and thus reduces the search space.
Based on the input value determination results for each NCD risk calc. item, and being influenced by Step 1, we observed a general trend: items with high information-extraction accuracy tend to have high input value determination accuracy, while items with low information-extraction accuracy tend to have low input value determination accuracy, as shown in the \textbf{TABLE VI} and \textbf{TABLE VII} in \textbf{APPENDIX}.
On the other hand, although item such as “advanced cancer” shows high extraction accuracy (f1-score: 0.8543) in Step 1, their input value determination accuracy is low (f1-score: 0.5033); we believe this is because the decision-rule logic is complex, which limits the generative performance of the lightweight LLM.
Moreover, the proposed pipeline benefits from few-shot examples containing noise (e.g., “mother, myocardial infarction”), which help the LLM assign “no” rather than "yes" because the evidence pertains to a family member rather than the patient.

\subsection{Limitations}

This study has several limitations.
First, all experiments were conducted in a resource-constrained setting without enough GPU resources or external network access, necessitating the use of a lightweight, locally hosted LLM.
Second, the dataset exhibits pronounced imbalance in the occurrence frequencies of individual NCD items, which may affect performance and generalizability.
Third, we evaluated our method only on EMR notes from Saiseikai Kumamoto Hospital; in future work, we will validate it on multi-institutional datasets from diverse hospitals.
Fourth, while we primarily report results on outpatient visit records for patients who underwent surgical resection for malignant gastric tumors, we also evaluated the approach on other EMR modalities, including outpatient intake and follow-up records.
Nevertheless, for a given NCD item, the input query should ideally be constructed from multiple EMR documents for the same patient; developing and assessing such multi-document query mechanisms is beyond the scope of this study and remains an avenue for future work.


\section{CONCLUSIONS}

In this research, we introduced an information-extraction enhanced retrieval-augmented generation (RAG) pipeline for determining the inputs required by surgical risk calculators. 
Experiments on real-world hospital electronic medical records (EMRs), spanning two principal stages of the pipeline, demonstrate consistent effectiveness at each stage and for every essential component.
Although our experiments focus on automating input determination for surgical risk calculators such as "yes" for input of "hypertension history", the approach generalizes to analogous query-determination tasks.
Our results indicate that extracting information upfront effectively narrows the scope of relevant evidence for final decision-making, enabling the large language models (LLMs) to reach more reliable conclusions.
A key advantage of the pipeline is that none of its constituent models requires task-specific fine-tuning.
Overall, these findings highlight the potential of the proposed pipeline to not only address the challenges of automating inputs for surgical risk calculators but also establish a generalizable framework for extracting structured signals from unstructured clinical text, such as automatically determining case-registration input data.

\addtolength{\textheight}{-1cm}   


\section*{APPENDIX}
Abbreviations and explanations for 16 NCD risk calc. items can be found in \textbf{TABLE V}.

\begin{table}[htp]
    \centering
    \caption{Abbreviations and explanations for 16 NCD items.} 

    \resizebox{0.46\textwidth}{!}{
    \begin{tabular}{c||c}
    \toprule
    Abbreviations & Explanations  \\ \hline
    HS  &  history of smoking  \\ 
    NCS &  number of cigarettes smoked \\
    NYS  &  number of years of smoking  \\
    DH  &  drinking habits   \\
    ADL  &   activities of daily living   \\
    HA  &   history of ascites   \\
    HTN   &   hypertension   \\
    MI  &   history of myocardial infarction  \\
    PCI  &   history of percutaneous coronary intervention \\
    CTS   &   history of cardiac surgery   \\
    PAD &  peripheral artery disease   \\
    PADS  & history of PAD-related surgery   \\
    HCD &  history of cerebrovascular disease   \\
    AC &  advanced cancer  \\
    LTST &  long-term steroid therapy   \\
    WL & weight loss  \\
    \bottomrule
    \end{tabular}
    }
    \label{tab:4}
\end{table}

In Stage 1, evaluation results of the proposed method combining NER and LLM (Claude Sonnet-4) for information extraction of different NCD risk calc. items are shown in \textbf{TABLE VI}.

\begin{table}[htp]
    \centering
    \caption{Evaluation results of the proposed method in Stage 1} 

    \resizebox{0.46\textwidth}{!}{
    \begin{tabular}{cccc}
    \toprule
    & Precision & Recall & F1-score \\ \hline
    HS      &   $.9835 \pm .003$    &   $.9719 \pm .007$    &   $.9772 \pm .005$    \\ 
    NCS     &   $.8472 \pm .023$    &   $.8899 \pm .018$    &   $.8653 \pm .013$    \\
    NYS     &   $.8105 \pm .011$    &   $.8669 \pm .010$    &   $.8346 \pm .010$    \\
    DH      &   $.9640 \pm .009$    &   $.9745 \pm .008$    &   $.9690 \pm .008$    \\
    ADL     &   $.9860 \pm .002$    &   $.9889 \pm .002$    &   $.9874 \pm .002$    \\
    HA      &   $.9201 \pm .012$    &   $.9952 \pm .010$    &   $.9538 \pm .007$    \\
    HTN     &   $.9829 \pm .004$    &   $.9837 \pm .004$    &   $.9832 \pm .004$    \\
    MI      &   $.9010 \pm .009$    &   $.9268 \pm .007$    &   $.9127 \pm .006$    \\
    PCI     &   $.9543 \pm .012$    &   $.9474 \pm .027$    &   $.9490 \pm .017$    \\
    CTS     &   $.8315 \pm .024$    &   $.8663 \pm .032$    &   $.8446 \pm .023$    \\
    PAD     &   $.7995 \pm .039$    &   $.8800 \pm .022$    &   $.8276 \pm .028$    \\
    PADS    &   $.8904 \pm .074$    &   $.8817 \pm .073$    &   $.8619 \pm .068$    \\
    HCD     &   $.9728 \pm .015$    &   $.9501 \pm .012$    &   $.9607 \pm .012$    \\
    AC      &   $.8467 \pm .009$    &   $.8886 \pm .008$    &   $.8543 \pm .010$    \\
    LTST    &   $.8321 \pm .008$    &   $.9282 \pm .009$    &   $.8703 \pm .008$    \\
    WL      &   $.9706 \pm .003$    &   $.9048 \pm .008$    &   $.9333 \pm .004$    \\
    \bottomrule
    \end{tabular}
    }
    \label{tab:5}
\end{table}

In Stage 2, evaluation results of the proposed method for few-shot RAG of different NCD risk calc. items using Llama-3.3 Swallow-70B are shown in \textbf{TABLE VII}.

\begin{table}[htp]
    \centering
    \caption{Evaluation results of the proposed method in Stage 2 (Llama-3.3 Swallow-70B)} 

    \resizebox{0.46\textwidth}{!}{
    \begin{tabular}{cccc}
    \toprule
    & Precision & Recall & F1-score \\ \hline
    HS      &   $.9309 \pm .009$    &   $.8256 \pm .012$    &   $.8515 \pm .014$    \\ 
    NCS     &   $.9722 \pm .002$    &   $.8172 \pm .015$    &   $.8731 \pm .012$    \\ 
    NYS     &   $.9600 \pm .001$    &   $.7101 \pm .012$    &   $.7742 \pm .013$    \\ 
    DH      &   $.8708 \pm .023$    &   $.9299 \pm .022$    &   $.8971 \pm .022$    \\ 
    ADL     &   $.9034 \pm .031$    &   $.9053 \pm .028$    &   $.8978 \pm .022$    \\ 
    HA      &   $.8363 \pm .062$    &   $.9170 \pm .071$    &   $.8684 \pm .065$    \\ 
    HTN     &   $.9105 \pm .023$    &   $.9059 \pm .021$    &   $.8977 \pm .012$    \\ 
    MI      &   $.7689 \pm .013$    &   $.8493 \pm .030$    &   $.8013 \pm .019$    \\ 
    PCI     &   $.8296 \pm .037$    &   $.7807 \pm .051$    &   $.7710 \pm .048$    \\ 
    CTS     &   $.6924 \pm .027$    &   $.8177 \pm .021$    &   $.7329 \pm .021$    \\ 
    PAD     &   $.6853 \pm .031$    &   $.8101 \pm .031$    &   $.7304 \pm .030$    \\ 
    PADS    &   $.6992 \pm .063$    &   $.7969 \pm .082$    &   $.7314 \pm .067$    \\ 
    HCD     &   $.9110 \pm .063$    &   $.8278 \pm .068$    &   $.8600 \pm .064$    \\ 
    AC      &   $.7029 \pm .011$    &   $.7067 \pm .041$    &   $.5033 \pm .023$    \\ 
    LTST    &   $.8124 \pm .016$    &   $.9137 \pm .019$    &   $.8493 \pm .016$    \\ 
    WL      &   $.9022 \pm .012$    &   $.8560 \pm .016$    &   $.8767 \pm .013$    \\ 
    \bottomrule
    \end{tabular}
    }
    \label{tab:6}
\end{table}

\section*{Ethical Consideration}
The research protocols were approved by the institutional review board at Saiseikai Kumamoto Hospital (approval number: 1287). 
All analyses were conducted using anonymized data processed to exclude personal information, in accordance with Japanese laws and regulations.



\begin{thebibliography}{99}

\bibitem{c1} J. R. Ayala Solares, F. E. D. Raimondi, Y. Zhu, F. Rahimian, D. Canoy, J. Tran, A. C. Pinho Gomes, A. H. Payberah, M. Zottoli, M. Nazarzadeh, N. Conrad, K. Rahimi, and G. Salimi-Khorshidi, Deep learning for electronic health records: A comparative review of multiple deep neural architectures. Journal of Biomedical Informatics, vol. 101, pp. 103337, 2020.
\bibitem{c2} J. Xu, X. Xi, J. Chen, V. S. Sheng, J. Ma, and Z. Cui, A survey of deep learning for electronic health records. Applied Sciences, vol. 12, no. 22, art. 11709, 2022.
\bibitem{c3} D. Xu, W. Chen, W. Peng, C. Zhang, T. Xu, X. Zhao, X. Wu, Y. Zheng, Y. Wang, and E. Chen, Large language models for generative information extraction: a survey. Frontiers of Computer Science, vol. 18, no. 6, art. 186357, 2024.
\bibitem{c4} Y. Wang, L. Wang, M. Rastegar-Mojarad, S. Moon, F. Shen, N. Afzal, S. Liu, Y. Zeng, S. Mehrabi, S. Sohn, and H. Liu, et al., Clinical information extraction applications: a literature review. Journal of Biomedical Informatics, vol. 77, pp. 34-49, 2018.
\bibitem{c5} Z. Huang, W. Xu, and K. Yu, Bidirectional LSTM-CRF Models for Sequence Tagging. arXiv preprint arXiv:1508.01991, 2015.
\bibitem{c6} J. Devlin, M.-W. Chang, K. Lee, and K. Toutanova, BERT: Pre-training of Deep Bidirectional Transformers for Language Understanding. Proceedings of the 2019 Conference of the North American Chapter of the Association for Computational Linguistics: Human Language Technologies (NAACL-HLT 2019), pp. 4171-4186, 2019.
\bibitem{c7} L. Zhuang, W. Lin, Y. Shi, and J. Zhao, A Robustly Optimized BERT Pre-training Approach with Post-training. Proceedings of the 20th Chinese National Conference on Computational Linguistics (CCL 2021), pp. 1218-1227, 2021.
\bibitem{c8} H. Naveed, A. U. Khan, S. Qiu, M. Saqib, S. Anwar, M. Usman, N. Akhtar, N. Barnes, and A. Mian, A comprehensive overview of large language models. ACM Transactions on Intelligent Systems and Technology, vol. 16, no. 5, pp. 1-72, 2025.
\bibitem{c9} D. Jimenez, N. Castano-Villegas, I. Llano, J. Martinez, L. Ortiz, L. Velasquez, and J. Zea, Pandora: an AI model for the automatic extraction of clinical unstructured data and clinical risk score implementation. 2025 IEEE Conference on Artificial Intelligence (CAI), pp. 1682-1688, 2025.
\bibitem{c10} B. Li, G. Fang, Y. Yang, Q. Wang, W. Ye, W. Zhao, and S. Zhang, Evaluating ChatGPT's information extraction capabilities: an assessment of performance, explainability, calibration, and faithfulness. arXiv preprint arXiv:2304.11633, 2023.
\bibitem{c11} I. Lopez, A. Swaminathan, K. Vedula, S. Narayanan, F. Nateghi Haredasht, S. P. Ma, A. S. Liang, S. Tate, M. Maddali, R. J. Gallo, N. H. Shah, and J. H. Chen, Clinical entity augmented retrieval for clinical information extraction. npj Digital Medicine, vol. 8, no. 1, pp. 45, 2025.
\bibitem{c12} P. Zhao, H. Zhang, Q. Yu, Z. Wang, Y. Geng, F. Fu, L. Yang, W. Zhang, J. Jiang, and B. Cui, Retrieval-augmented generation for AI-generated content: A survey. arXiv preprint arXiv:2402.19473, 2024.
\bibitem{c13} O. Bodenreider, The unified medical language system (UMLS): integrating biomedical terminology. Nucleic Acids Research, vol. 32, no. suppl\_1, pp. D267-D270, 2004.
\bibitem{c14} Y. Uno, R. Ishii, D. Shibata, K. Ishikawa, K. Sadamasa, K. Shibuya, M. Tsujikawa, A. Nakagawa, M. Oyamada, M. Kubo, and Y. Katori, A Prototype of AI Assistant for Summarizing Treatment Progress with Large Language Models. JSAI2024, pp. 3S5OS7c02-3S5OS7c02, 2024.
\bibitem{c15} A. Claude, Claude Sonnet 4. Anthropic. Available online: https://www.anthropic.com/claude/opus.
\bibitem{c16} L. Swallow, Llama 3 Swallow. Available online: https://swallow-llm.github.io/llama3-swallow.ja.html.
\bibitem{c17} L. Swallow, Llama 3.3 Swallow 70B v0.4. Available online: https://swallow-llm.github.io/llama3.3-swallow.ja.html.
\bibitem{c18} A. Yang, A. Li, B. Yang, B. Zhang, B. Hui, B. Zheng, B. Yu, C. Gao, C. Huang, C. Lv, C. Zheng, D. Liu, F. Zhou, F. Huang, F. Hu, H. Ge, H. Wei, H. Lin, J. Tang, J. Yang, J. Tu, J. Zhang, J. Yang, J. Yang, J. Zhou, J. Zhou, J. Lin, K. Dang, K. Bao, K. Yang, L. Yu, L. Deng, M. Li, M. Xue, M. Li, P. Zhang, P. Wang, Q. Zhu, R. Men, R. Gao, S. Liu, S. Luo, T. Li, T. Tang, W. Yin, X. Ren, X. Wang, X. Zhang, X. Ren, Y. Fan, Y. Su, Y. Zhang, Y. Zhang, Y. Wan, Y. Liu, Z. Wang, Z. Cui, Z. Zhang, Z. Zhou, and Z. Qiu, Qwen3 technical report. arXiv:2505.09388 [cs.CL], 2025.
\bibitem{c19} H. Song, J. Choi, and M. Kim, Ext2Gen: Alignment through Unified Extraction and Generation for Robust Retrieval-Augmented Generation. arXiv preprint arXiv:2503.04789, 2025.
\bibitem{c20} Y. Kondo, Y. Matsuura, Y. Kawaguchi, J. Ichinose, M. Nakao, S. Okumura, Y. Satoh, and M. Mun, Validation of the Japanese National Clinical Database Risk calculator for lung cancer surgery focused on postoperative morbidity. General Thoracic and Cardiovascular Surgery, vol. 69, no. 8, pp. 1222–1229, 2021.
\bibitem{c21} T. Kawaguchi, F. Watanabe, K. Adachi, H. Kuru, H. Tarumi, C. Tsuji, S. Iwanaka, Y. Sakakura, T. Nishimura, M. Naito, and H. Ibata, EP07.01-05 A Study of the Characteristics of Lung Cancer Surgery Cases in the Elderly and the Usefulness of the Japanese NCD risk calculator. Journal of Thoracic Oncology, vol. 18, no. 11, suppl., pp. S508–S509, 2023.
\bibitem{c22} Y. Zhang, M. Li, D. Long, X. Zhang, H. Lin, B. Yang, P. Xie, A. Yang, D. Liu, J. Lin, F. Huang, and J. Zhou, Qwen3 Embedding: Advancing Text Embedding and Reranking Through Foundation Models. arXiv preprint arXiv:2506.05176, 2025.
\bibitem{c23} Chroma-Core, Chroma: Open-source vector database for AI applications. GitHub repository, https://github.com/chroma-core/chroma. Apache-2.0 License.


\end{thebibliography}
\end{document}